\documentclass[11pt]{article}

\usepackage[final]{acl}

\usepackage{times}
\usepackage{latexsym}

\usepackage[T1]{fontenc}
\usepackage[utf8]{inputenc}

\usepackage{microtype}

\usepackage{inconsolata}

\usepackage{graphicx}

\usepackage{url}
\usepackage{xurl}
\usepackage{hyperref}  % clickable links
\usepackage{tabularx}
\usepackage{booktabs}
\usepackage[most]{tcolorbox}

\usepackage{tikz}
\usetikzlibrary{arrows.meta, positioning, fit, shapes.misc}
\usepackage{adjustbox} % optional, for max width fit

\hypersetup{
  pdftitle={FineSum: Compact LLM Adaptation for Enterprise Issue Summarization and KB Retrieval},
  pdfauthor={Murat Kalender, Jeannie M. Fitzgerald, Samaksh Gulati, Aashutosh Nema, Ian Roche, Mustafa S. Cetin},
  pdfkeywords={issue summarization, knowledge distillation, QLoRA, enterprise support, knowledge base retrieval}
}

\title{\textbf{FineSum}: Compact LLM Adaptation for Enterprise Issue Summarization and KB Retrieval}

\author{
\textbf{
Murat Kalender\textsuperscript{1} \quad
Jeannie M. Fitzgerald\textsuperscript{2} \quad
Samaksh Gulati\textsuperscript{1}
} \\[0.4em]
\textbf{
Aashutosh Nema\textsuperscript{1} \quad
Ian Roche\textsuperscript{2} \quad
Mustafa S. Cetin\textsuperscript{1}
} \\[0.7em]
{\small \textsuperscript{1}Dell Technologies, Austin, Texas, USA} \\
{\small \textsuperscript{2}Dell Technologies, Limerick, Ireland}
}

\begin{document}
\maketitle

\begin{abstract}
Enterprise technical support logs are noisy, multi-authored, and verbose,
substantially degrading retrieval and triage systems that depend on clean
diagnostic signals. We propose \textbf{\mbox{FineSum}}, a compact 8B-parameter LLM
trained via distillation from a \texttt{LLaMA-3.3-70B-Instruct}
teacher using teacher-generated one-sentence summaries, requiring no
human-written training summaries. The distillation targets a strict output contract: every
summary is constrained to a single sentence, must preserve exact error codes
and component identifiers, and must be PII-free. Under FineSurE evaluation,
\mbox{FineSum} closely matches the teacher's factuality while substantially improving
conciseness over instruction-tuned 8B baselines. In a 300-case evaluation across 15 issue categories, domain experts
observed no PII in the outputs and measured 96.1\% entity recall. In a real enterprise case-to-KB retrieval task, augmenting raw case descriptions with
\mbox{FineSum} summaries improves Recall@3 by up to 3.5 points on BM25
($p<0.001$) without changing the underlying retriever, index, or ranking model;
the corresponding gains on the dense NV-Embed retriever are small and not
statistically significant, so the demonstrated benefit is specific to lexical
retrieval in this setting. These results support teacher-supervised adaptation
of compact LLMs as a practical and deployment-efficient normalization step for
enterprise support workflows.
\end{abstract}

\section{Introduction}
Enterprise technical support logs, including emails, chats, ticket updates,
and call transcripts, are lengthy, multi-authored, and inconsistent, which
degrades retrieval, triage, and incident classification systems that rely
on clean diagnostic
signals~\citep{ko2006linguistic, he2021survey, marcuzzo2022multi,
Faheem2025_Enhancing_IT_Incident_Management}. A support case is a
customer-reported technical incident that accumulates an initial problem
description, product and system context, diagnostic logs, troubleshooting
updates, and resolution notes as engineers
collaborate~\citep{he2021survey, marcuzzo2022multi}. KB articles, by
contrast, are concise technical documents optimized for clarity and
reusability. This structural mismatch, compounded by lexical variation in
how problems are described~\citep{ko2006linguistic}, creates a semantic gap
that conventional retrieval methods struggle to bridge.

Issue summarization provides a natural mechanism to mitigate these
challenges by compressing noisy logs into concise issue statements that
preserve key diagnostic signals. Enterprise support tickets contain
product-specific terminology, hardware components, and idiosyncratic error
codes, requiring \emph{domain-adapted} models that capture technical
vocabulary accurately. Yet high-quality human-written summaries are scarce
and expensive to produce at scale, severely limiting supervised training
data.

\begin{figure*}[t]
  \centering
  \includegraphics[width=\textwidth]{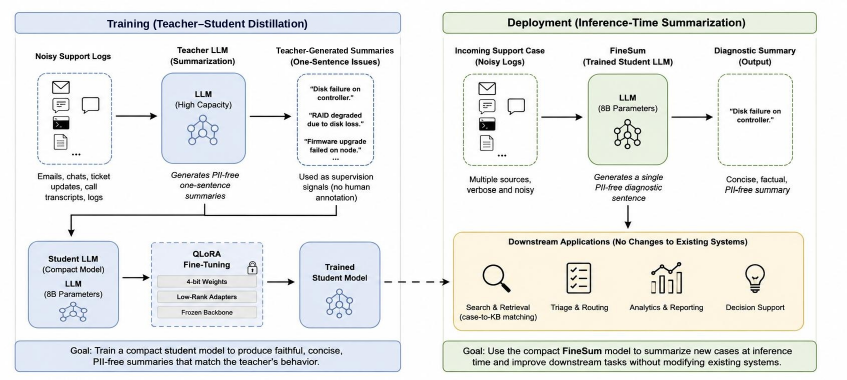}
\caption{\textbf{FineSum overview.} Distillation from a large teacher
into a compact student for PII-free enterprise issue summarization.}
  \label{fig:overview}
\end{figure*}

We introduce \textbf{\mbox{FineSum}}, a compact LLM student summarizer
(\texttt{LLaMA-3.1-8B}, 8B parameters) trained by distillation from
teacher-generated summaries, following the pseudo-labeling
paradigm~\citep{Lee2013PseudoLabelT}, without human-written training
summaries. As illustrated in Figure~\ref{fig:overview}, a large teacher,
\texttt{LLaMA-3.3-70B-Instruct}~\citep{llama33modelcard}, generates
one-sentence, terminology-preserving summaries used to adapt the student
via supervised fine-tuning or parameter-efficient QLoRA~\citep{dettmers2023qlora},
distilling the teacher's fact-selection behavior into a compact model
practical for on-premise enterprise deployment. Our core contribution
beyond the distillation recipe is an \emph{enterprise-specific output
contract}: every summary is constrained to a single sentence, must
preserve exact error codes and component identifiers, and must be
PII-free. This contract is encoded in the teacher prompt and the
student's training targets, providing the
consistent, machine-readable issue representations required by downstream
retrieval and triage pipelines.

\mbox{FineSum} closely matches the teacher's factuality under FineSurE
evaluation~\citep{song2024finesure} while substantially improving
conciseness over instruction-tuned 8B baselines. In the evaluated sample,
domain experts observed no PII in the outputs and high entity recall
across diverse issue categories. In a real-world case-to-KB retrieval workflow,
augmenting support case queries with \mbox{FineSum} summaries yields
statistically significant improvements on BM25 and matches 70B-teacher
retrieval performance on NV-Embed~\citep{nvembed}, all without modifying
the underlying retriever, index, or ranking model.

This work makes three contributions: (i)~\textbf{\mbox{FineSum}}, a compact
domain-adapted LLM for one-sentence issue summarization that targets
the output contract, tailored for enterprise KB retrieval;
(ii)~a training pipeline distilling a 70B teacher into an 8B
student using only teacher-generated summaries; and (iii)~empirical
evidence on a proprietary support case retrieval test set that
domain-adapted summaries yield statistically significant improvements on
lexical retrieval and match teacher-level performance on dense retrieval,
with human-evaluated output-contract compliance.

\section{Related Work}
\label{sec:related}

Research relevant to \mbox{FineSum} lies at the intersection of technical
summarization, domain adaptation, and enterprise retrieval. In contrast
to prior work that primarily targets human-facing summaries, we study
summarization as a retrieval-oriented normalization step in a
case-to-KB matching pipeline.

Transformer-based sequence-to-sequence models such as BART and T5 achieve
strong results across standard text-generation and summarization
benchmarks~\citep{lewis-etal-2020-bart,raffel2020t5}. Their application to
noisy, multi-author enterprise support logs remains comparatively
underexplored. Recent industry-track work addresses customer support summarization
in complementary ways: \citet{wu2025incremental} propose incremental
note-taking during live conversations to reduce agent cognitive load,
while \mbox{FineSum} targets offline distillation of full multi-turn logs into
compact diagnostic summaries for downstream retrieval. On RAG output
quality, \citet{sankararaman2024provenance} introduce a lightweight
NLI-based fact-checker for retrieval-augmented generation; \mbox{FineSum} is
complementary, operating upstream by producing cleaner, more factual
query representations before retrieval occurs.

Our use of summaries to rewrite noisy queries connects to query
reformulation and query-focused summarization for improving
retrieval~\citep{nogueira2019doc2query, wang2023query2doc, gao2023hyde},
which shows that LLM-generated query expansions or hypothetical documents
can benefit both lexical and dense retrievers. \mbox{FineSum} differs in that
summaries are generated under the output contract by a distilled
on-premise 8B model rather than a large proprietary LLM at inference
time.

Domain-adaptive pretraining can improve language models in specialized
settings~\citep{gururangan2020don}, motivating adaptation to enterprise
support data. Parameter-efficient techniques such as
LoRA~\citep{hu2022lora} and QLoRA~\citep{dettmers2023qlora} enable
fine-tuning under resource constraints. Distilling
large LLMs into compact models has been shown effective across
tasks: InheritSumm~\citep{xu-etal-2023-inheritsumm} distills GPT into a
compact general-purpose summarizer, and \citet{samarinas2025distillation} 
train a compact 3B re-ranker via reasoning distillation that outperforms models 
over 20 times larger on BRIGHT~\citep{su2024bright}.

\mbox{FineSum} shares this established teacher--student distillation
recipe, and we do not claim a new distillation algorithm; the boundary
with the closest prior work is one of problem formulation.
InheritSumm~\citep{xu-etal-2023-inheritsumm} distills GPT-3.5 into a
398M-parameter model over a large multi-domain corpus and targets
versatility across zero-shot, few-shot, prefix-tuning, and fully
supervised summarization. \mbox{FineSum} instead addresses
retrieval-oriented normalization of noisy, multi-turn enterprise support
logs without human-written summary targets, and imposes a domain-specific
output contract: one sentence, exact technical identifiers, no resolution
content, and no PII. Our evaluation follows from that formulation,
emphasizing contract compliance, technical-entity retention, controlled
lexical and dense retrieval, and deployment efficiency rather than
general-purpose summarization quality.
Section~\ref{methodology} describes the resulting pipeline, and
Section~\ref{experiments} evaluates it both intrinsically and in a
case-to-KB retrieval setting.

\section{Methodology}
\label{methodology}
\mbox{FineSum} consists of two components: a \textbf{Dataset Builder}
(Section~\ref{sec:dataset-builder}) that constructs a teacher-generated
training corpus from raw support logs using a large teacher model,
and an \textbf{Issue Summarizer}
(Section~\ref{sec:issue-summarizer}) that fine-tunes a compact 8B
student on those teacher-generated targets without human-written summaries.
The adapter can be refreshed periodically as case distributions shift
without modifying the retrieval pipeline.

\subsection{FineSum Dataset Builder}
\label{sec:dataset-builder}
\textbf{Case Log Preparation.} The Dataset Builder transforms raw
historical support logs into a balanced, teacher-generated training
corpus. We perform stratified sampling across historical issue types
defined by support agents to ensure balanced coverage of the issue
distribution; for deployments lacking explicit issue-type labels,
embedding-based clustering can be used to derive topical groupings
prior to sampling, ensuring the corpus reflects both frequent and
rare failure modes.

\textbf{Teacher Summary Generation.} Since human-written summaries are
scarce, we use \texttt{LLaMA-3.3-70B-Instruct} to generate
one-sentence teacher-generated summaries preserving domain-critical details
(components, symptoms, error messages) while filtering non-technical
content:
\begin{tcolorbox}[colback=gray!5,colframe=black!40,title=Prompt Template,
  before skip=0.5em,after skip=0.5em,
  top=2pt,bottom=2pt,left=3pt,right=3pt]
\small
You are a support assistant for enterprise server products.\\
Summarize the technical issue in one sentence.\\[2pt]
\textbf{Rules:}\\
1) Include product/model if available.\\
2) Specify affected component and symptom.\\
3) Retain exact error messages, codes, or event IDs.\\
4) Exclude resolutions, troubleshooting steps, and all customer identifiers.
\end{tcolorbox}
\noindent\textbf{Example.} The exchange below is synthetic and is
included for illustration only; it reproduces no customer data.
\begin{quote}
\small
\textbf{Raw Case Log:}
``[Email] Server reports disk read errors on drive bay 2 (Event ID:
0xB4). Customer ran diagnostics. Contact: Jane S, 555-5678.''

\textbf{Teacher-Generated Summary:}
``Disk read failure on drive bay 2 (Event ID: 0xB4).''
\end{quote}
\noindent As illustrated above, these teacher-generated summaries serve as
fine-tuning targets for the student model, preserving diagnostic
signals such as error codes and component identifiers while
filtering PII, resolution steps, and conversational noise.
PII in long, multi-turn logs is irrelevant to KB retrieval and adds
noise to both retrieval and fine-tuning; if retained in the training
targets, it would also teach the student to reproduce it in newly
generated summaries. The contract is not a whole-case anonymization
mechanism: the case description is a short, agent-written record that
may itself contain PII and remains subject to the access controls of
the original case. The contract instead prevents the generated summary
from reproducing or propagating PII drawn from the full interaction
log.

\subsection{FineSum Issue Summarizer}
\label{sec:issue-summarizer}
We fine-tune \texttt{LLaMA-3.1-8B}~\citep{llama3modelcard} variants
on teacher-generated summaries to convert multi-turn support
logs into concise one-sentence issue statements, prioritizing
factual signals (e.g., error codes and component identifiers) over
stylistic fluency. We explore two adaptation strategies:
(i)~\textit{Supervised Fine-tuning (SFT)}, serving as a quality
upper bound on factuality and completeness, and
(ii)~\textit{QLoRA}~\citep{dettmers2023qlora} for parameter-efficient
deployment under enterprise resource constraints. Both use standard
token-level cross-entropy loss over teacher-generated
summaries, with a one-sentence output constraint enforced at
inference following the extreme summarization paradigm~\citep{narayan2018don};
this limits exposure to irrelevant log content that can distract
the model from core diagnostic signals~\citep{shi2023large} and
improves alignment with KB article terminology.
Prompt-only approaches were excluded because preliminary internal
experiments showed frequent PII retention and output-contract
violations. Reinforcement Learning from Human Feedback (RLHF) was 
excluded given the zero human annotation constraint of our pipeline.
\texttt{LLaMA-3.1-8B} was selected at the start of the study as a stable
compact model that supported QLoRA and met our on-premise serving
constraints; sharing a model family with the
\texttt{LLaMA-3.3-70B-Instruct} teacher also simplified training and
deployment. 

\subsection{KB Retrieval with FineSum Summaries}
\label{sec:retrieval-usecase}
Case-to-KB retrieval is a primary evaluation target of \mbox{FineSum}:
by converting noisy multi-turn logs into concise, terminology-aligned
issue statements, \mbox{FineSum} summaries serve as cleaner query
representations that reduce vocabulary mismatch between support
logs and KB articles. We evaluate this with both lexical (BM25)
and dense (NV-Embed) retrievers. A dense index is built over KB
articles by encoding each article $d_j$ as $\mathbf{k}_j =
\mathrm{Encoder}(d_j)$. For query augmentation, we form the augmented
query $\tilde{c}_i$ for case $i$ by concatenating its case description
$c_i$ with the corresponding \mbox{FineSum} summary, and encode it as
$\mathbf{q}_i = \mathrm{Encoder}(\tilde{c}_i)$. Retrieval then
proceeds via:
\[
\mathrm{KB}(i) = \operatorname{arg\,max}_{j} \,
\mathrm{sim}(\mathbf{q}_i, \mathbf{k}_j).
\]
This aligns query embeddings with the formal terminology of KB
articles rather than the informal, verbose language of raw support
logs.

\section{Experiments}
\label{experiments}
We evaluate FineSum's summarization quality and its downstream utility
for retrieval. Our primary goal is to validate that domain-adapted
summaries are (i) more diagnostically precise, filtering conversational
noise while preserving core technical signals such as error codes and
component identifiers, and (ii) more effective as query representations,
as measured by Recall@k in case-to-KB retrieval.

\subsection{Experimental Setup}
\label{sec:setup}
\textbf{Dataset and Terminology.} We use 15,000 enterprise support
cases across 15 technical categories (e.g., Memory, Disk), split 80/20
for training and testing (12,000 and 3,000 cases respectively). Each
case consists of a \emph{case description} (a short structured summary
written by the support agent at ticket creation, typically 1--3
sentences) and a \emph{support log} (the full multi-turn interaction
history). Each case is linked to exactly one \emph{KB article} (188
unique KB articles in total); of the 3,000 test cases, 2{,}200 have a
verified KB link used exclusively for retrieval evaluation.

\textbf{FineSum Training.} The student (\texttt{LLaMA-3.1-8B}) is
fine-tuned using: (i)~\emph{SFT} (2 epochs, LR $2\times10^{-5}$, BS
1, 12 hours, 20~GB checkpoints), and (ii)~\emph{QLoRA} (2 epochs, LR
$1\times10^{-4}$, rank 32, 4-bit NF4, under 1 hour, 327~MB adapter).
Throughout, we abbreviate the teacher model
(\texttt{LLaMA-3.3-70B-Instruct}) as \textbf{TS} and the \mbox{FineSum}
student model (\texttt{LLaMA-3.1-8B}) as \textbf{FS}.

\textbf{Summarization Evaluation.} We assess summary quality with
FineSurE~\citep{song2024finesure}, an LLM-as-judge
evaluator~\citep{zheng2023judging} using GPT-5.1~\citep{openai2025gpt5systemcard}
as judge. We report four metrics: \textbf{Factuality Error} (hallucination rate; lower is
better), \textbf{Faithfulness} (fraction of entailed statements),
\textbf{Completeness} (coverage of ground-truth facts), and
\textbf{Conciseness} (information density).

\textbf{Retrieval Evaluation.} We measure case-to-KB retrieval using
Recall@3 and Recall@5. A FAISS~\citep{douze2025faiss} index is built
over KB articles using \texttt{NV-Embed}. We compare query
representations spanning raw case descriptions, truncated log controls,
case-description summaries, full-log summaries from both teacher and
\mbox{FineSum} student, and GPT-5.1-generated summaries as a proprietary frontier-model reference.

\begin{table*}[t]
\centering
\small
\begin{tabular*}{\textwidth}{l @{\extracolsep{\fill}} cccc}
\toprule
\bf Model & \bf Factuality Error $\downarrow$ & \bf Faithfulness $\uparrow$
& \bf Completeness $\uparrow$ & \bf Conciseness $\uparrow$ \\
\midrule
\texttt{70B-Instruct} (Teacher) & 29.1 & 72.4 & 99.3 & 99.5 \\
\midrule
\texttt{8B-SFT} & \textbf{31.7} & 68.1 & 84.3 & 86.3 \\
\texttt{8B-QLoRA} & 33.1 & \textbf{68.2} & 83.1 & \textbf{89.2} \\
\texttt{8B-Instruct-SFT} & 36.2 & 64.6 & \textbf{89.9} & 45.7 \\
\texttt{8B-Instruct-QLoRA} & 36.3 & 63.9 & 89.0 & 50.4 \\
\texttt{8B (Base)} & 46.3 & 63.8 & 62.8 & 42.3 \\
\texttt{8B-Instruct} (zero-shot) & 53.4 & 49.2 & 83.3 & 87.0 \\
\bottomrule
\end{tabular*}
\caption{FineSurE results (GPT-5.1 judge).
\texttt{70B-Instruct} serves as the teacher reference. Among 8B students,
\texttt{8B-SFT} achieves the lowest Factuality Error while \texttt{8B-QLoRA}
achieves the best conciseness and overall efficiency--quality tradeoff.
\texttt{8B (Base)} confirms that gains stem from teacher-supervised adaptation,
not base model priors.}
\label{tab:finetune-results}
\end{table*}

\subsection{Domain-Adaptive Summarization Evaluation}
\label{exp:finetuning}
We evaluate \mbox{FineSum} under two adaptation strategies, full supervised
fine-tuning and parameter-efficient QLoRA, and compare them
against instruction-tuned baselines. Table~\ref{tab:finetune-results}
reports scores across the four FineSurE dimensions.

The \texttt{8B-Instruct} (zero-shot) baseline exhibits a high Factuality
Error (53.4\%), confirming that instruction-tuned chat models are less
suitable for technical summarization without domain adaptation. The two
baselines reveal distinct failure modes: \texttt{8B (Base)} suffers from
weak instruction following (Completeness 62.8\%, Conciseness 42.3\%), while
\texttt{8B-Instruct} (zero-shot) follows the prompt structure but
hallucinates heavily in the technical domain. Notably, while zero-shot
prompting achieves competitive conciseness under FineSurE's density metric
(87.0\%), preliminary experiments showed that it consistently retained PII
and produced outputs that violated the enterprise output contract, motivating
fine-tuning-based adaptation. Both failure modes are resolved by
teacher-supervised adaptation: our best 8B student on factuality,
\texttt{8B-SFT}, reduces Factuality Error to 31.7\%, closing most of the
gap to the 70B teacher (29.1\%, a difference of 2.6 points).

Instruction-tuned variants achieve very high Completeness scores
($\sim$90\%) but suffer from severe Conciseness degradation
($\sim$45--50\%) and increased hallucination, indicating that
chat-style priors conflict with the terse, signal-preserving
requirements of enterprise issue summaries
(\texttt{8B-Instruct-SFT} and \texttt{8B-Instruct-QLoRA}).
By contrast, \texttt{8B-QLoRA} attains competitive factuality
(33.1\%) while producing the most concise summaries among all
8B variants (89.2\%), making it the preferred choice for
deployment under enterprise resource constraints.

To validate FineSurE's applicability to technical logs, we conducted a
human evaluation with two domain experts (enterprise support agents)
covering 300 cases (20 per issue type, 15 categories), with
inter-annotator agreement of $\approx$95.4\%. As reported in
Table~\ref{tab:human-eval}, the results corroborate automated trends: \texttt{8B-QLoRA} matches or exceeds the 70B teacher
across all contract-level metrics---Error Code Recall 91.7\%
vs.\ 75.0\%, Entity Recall 96.1\% vs.\ 91.5\%\footnote{Entity Recall
is computed as a micro-average over per-case entity matches across all
entity types; the aggregate therefore need not equal the simple mean of
the three category-level rates reported in
Table~\ref{tab:human-eval}.}---while both models achieve 100\% PII-Free
Rate. Compliance is nonetheless high rather than perfect: the student
omitted 8.3\% of reference error codes, 3.0\% of components, and 4.1\%
of symptoms. No PII was observed in its outputs on this 300-case
sample, which we report as sample evidence of contract compliance
rather than as a guarantee.

\begin{table}[t]
\centering
\small
\begin{tabular}{l c c}
\toprule
\textbf{Metric} & \textbf{TS 70B} & \textbf{FS 8B (QLoRA)} \\
\midrule
Error Code Recall      & 75.0  & \textbf{91.7} \\
Component Recall       & 97.0  & 97.0 \\
Symptom Recall         & 93.9  & \textbf{95.9} \\
Entity Recall (avg)    & 91.5  & \textbf{96.1} \\
PII-Free Rate          & 100.0 & 100.0 \\
\midrule
Avg Quality (1--3)     & 1.69  & \textbf{1.80} \\
\bottomrule
\end{tabular}
\caption{Human evaluation by two domain experts on 300 test cases.  Percentages except
Avg Quality; bold: better.}
\label{tab:human-eval}
\end{table}

\subsection{Retrieval Use-Case Evaluation}
\label{exp:retrieval}
To assess the downstream utility of \mbox{FineSum} summaries, we evaluate them
in a case-to-KB retrieval setting using two widely adopted retrievers:
BM25 and the dense encoder NV-Embed.
Table~\ref{tab:retrieval-results} reports Recall@3 and Recall@5 for
several query representations derived from raw case logs and \mbox{FineSum}
outputs. Query augmentation is performed by concatenating the raw case
description with the \mbox{FineSum} generated full-log summary. We additionally
include GPT-5.1-generated log summaries as a strong proprietary frontier-model reference. Statistical significance is assessed via paired
bootstrap resampling (10{,}000 resamples) over the $N{=}2{,}200$ test
cases, comparing each augmented representation against its corresponding
CD-only baseline.

\begin{table}[t]
\centering
\small
\begin{tabular}{l l c c}
\toprule
\textbf{Retriever} & \textbf{Query Representation} & \textbf{R@3} & \textbf{R@5} \\
\midrule
BM25      & CD                         & 30.35 & 41.71 \\
BM25      & CD + Trunc-Log (13w)       & 29.21 & 40.57 \\
BM25      & CD + Log-S (TS 70B)        & 33.58 & 45.80 \\
BM25      & CD + Log-S (FS 8B)         & 33.85 & 45.98 \\
BM25      & CD + Log-S (GPT-5.1)       & 35.53 & 47.21 \\
\midrule
NV-Embed  & CD                         & 43.12 & 53.61 \\
NV-Embed  & CD-S (TS 70B)              & 40.03 & 50.48 \\
NV-Embed  & CD-S (FS 8B)               & 41.12 & 49.98 \\
NV-Embed  & CD + Trunc-Log (13w)       & 43.03 & 53.88 \\
NV-Embed  & CD + Log-S (TS 70B)        & 43.98 & 54.75 \\
NV-Embed  & CD + Log-S (FS 8B)         & 44.03 & 54.16 \\
NV-Embed  & CD + Log-S (GPT-5.1)       & \textbf{44.25} & \textbf{55.20} \\
\bottomrule
\end{tabular}
\caption{Retrieval results (BM25 and NV-Embed). CD: Case Description;
CD-S: Case Description Summary (no full log); Log-S: Full Log Summary;
Trunc-Log: log truncated to 13 words (95th pct.\ of summary lengths);
TS: Teacher (70B); FS: FineSum (8B). Bold: global best per column.
Statistical significance of CD + Log-S (FS 8B) gains over the CD
baseline is reported in the main text.}
\label{tab:retrieval-results}
\end{table}

\textbf{BM25.} Augmenting the raw case description with a \mbox{FineSum}
full-log summary (CD + Log-S, FS 8B) yields a +3.5~point gain in
Recall@3 (95\% CI $[+2.23, +4.82]$) and a +4.27~point gain in
Recall@5 (95\% CI $[+2.95, +5.63]$) over using the case description
alone, with both improvements statistically significant ($p<0.001$,
paired bootstrap). The 70B teacher's log summaries (CD + Log-S, TS
70B) yield slightly lower BM25 performance (R@3 33.58, R@5 45.80),
confirming that the compact 8B student meets or exceeds the teacher on
lexical retrieval at substantially lower deployment cost. The CD +
Trunc-Log control, which appends raw log text truncated to 13 words
(the 95th percentile of \mbox{FineSum} summary lengths), actively
\emph{hurts} BM25 performance relative to CD alone (R@3: 29.21
vs.\ 30.35), confirming that gains from log-summary augmentation arise
from semantic normalization rather than from simply appending additional
log tokens.

\textbf{NV-Embed.} On the dense retriever the picture differs in two
important respects. First, replacing the raw case description with a
summary alone (CD-S) substantially \emph{hurts} retrieval: CD-S (FS
8B) drops to R@3 41.12 and CD-S (TS 70B) to 40.03, both well below
the CD baseline of 43.12. This indicates that dense encoders rely on
lexical anchors present in the raw description that are lost upon
replacement. Second, augmenting CD with a full-log summary (CD + Log-S,
FS 8B) yields only a small numerical improvement over CD alone that
does not reach statistical significance ($\Delta$R@3 $=+0.91$, 95\%
CI $[-0.32, +2.18]$; $\Delta$R@5 $=+0.55$, 95\% CI $[-0.64, +1.77]$,
paired bootstrap; $p=0.16$ and $p=0.40$, respectively). These findings
suggest that dense encoders such as NV-Embed already extract
sufficient semantic signal from raw case descriptions, leaving limited
headroom for summary-based query normalization. The CD + Trunc-Log
control performs marginally below CD (R@3: 43.03 vs.\ 43.12),
corroborating that raw token appending provides no benefit for dense
retrieval either. Consistent with BM25 results, the \mbox{FineSum} 8B
student matches or slightly exceeds the 70B teacher at the augmentation
setting (CD + Log-S, FS 8B: R@3 44.03 vs.\ TS 70B: 43.98),
indicating that distillation preserves retrieval-relevant content at
substantially lower deployment cost.

\textbf{Discussion.} These results reveal a clear retriever-dependent
pattern: \mbox{FineSum} summaries significantly improve \emph{lexical}
retrieval (BM25), where vocabulary mismatch between noisy support logs
and formal KB articles is a dominant failure mode, but do not
significantly improve an already strong \emph{dense} retriever on this
dataset. Notably, for dense retrieval, replacing the case description
with a summary degrades performance, underscoring that augmentation
rather than replacement is the correct integration strategy. The
GPT-5.1 frontier reference achieves the highest scores on both
retrievers, with a remaining gap of 1.68 R@3 points on BM25 and
0.22 on NV-Embed over \mbox{FineSum}, indicating that headroom exists
for stronger summarizers while the compact 8B student remains a
favorable on-premise alternative.

\subsection{Deployment Efficiency and Operational Impact}
\label{exp:deployment}

\textbf{Resource Efficiency.} The 70B teacher requires approximately
140~GB of memory for FP16 weights, typically necessitating multi-GPU
deployment. In contrast, \texttt{FineSum-8B}, quantized to 4-bit NF4
precision, fits within $\sim$6~GB of VRAM in practice, yielding an
approximate \textbf{${\sim}20\times$ reduction in memory footprint} and
enabling single-GPU deployment on commodity hardware such as an A10-24GB,
in alignment with on-premise data-residency constraints.

\textbf{Inference Performance.} Deployed for one pilot product line within
a secure VPC, \mbox{FineSum} processes approximately 150{,}000 summary
requests per month on a single A10 node, with median inference latency of
approximately 300~ms and p95 under 800~ms, well within service-level
objectives (SLO).

\textbf{Operational Impact.} In a pilot A/B rollout spanning 10 weeks and
12,000 support cases, \mbox{FineSum} was associated with a statistically significant increase of approximately 2.1 percentage points (from 73.2\% to 75.3\%, $p<0.05$)
in agent thumbs-up rate on retrieved KB articles, alongside directional
reductions of $\sim$2\% in mean resolution time and $\sim$3\% in repeat
contacts.

\textbf{Maintenance and Scalability.} A periodic QLoRA refresh cycle
($<$1~hour on a single A10-24GB) is sufficient to address distribution
shift from new hardware releases. Planned rollout to additional product
lines is projected to exceed 500,000 monthly requests, deployable on a
small GPU cluster without architectural changes.

\section{Conclusion}
\label{conc}
We introduced \textbf{\mbox{FineSum}}, a domain-adapted summarization model
that distills the behavior of a large teacher into an efficient 8B
student, extracting concise, terminology-aligned issue statements from
noisy enterprise support logs without requiring human-written training summaries.
FineSurE evaluation and human domain expert studies show substantial
reductions in factuality errors and high conciseness (89.2\%) compared
to instruction-tuned baselines, which suffer from verbose outputs
(45--50\% conciseness) despite comparable completeness. Beyond intrinsic quality, augmenting raw case descriptions with \mbox{FineSum} summaries of multi-turn logs yields statistically significant
improvements in lexical retrieval of up to 3.5 Recall@3 points on
BM25, with the compact 8B student matching or exceeding the 70B teacher
at the augmentation setting on both retrievers, at substantially lower
deployment cost. On the dense NV-Embed retriever the corresponding gains over
the case-description baseline are small and not statistically significant; we
therefore present \mbox{FineSum} as beneficial for lexical retrieval in this
setting rather than as a universal query-normalization step.

% \clearpage
\section*{Ethics Statement}

This work uses proprietary enterprise support logs that contain sensitive operational information. All experiments were conducted in a secure, access-controlled environment under organizational governance policies. The source logs may contain Personally Identifiable Information (PII) and were processed only within that environment; the teacher was prompted to exclude PII from the generated targets, and no raw text is released. In accordance with the ACL Policy on AI Writing and Coding Assistance, we disclose that during manuscript preparation generative AI tools were used only for language refinement (e.g., paraphrasing and stylistic polishing); all scientific ideas, analyses, and methodological decisions were made by the authors.

\section*{Reproducibility Statement}
We report all implementation details needed to reproduce our methodology
within the paper, including pre-processing steps, the teacher summary
generation prompt (Section~\ref{sec:dataset-builder}), \mbox{FineSum}
fine-tuning configurations for both SFT and QLoRA
(Section~\ref{sec:setup}), the FineSurE evaluation protocol, and the
retrieval experiment setup (Section~\ref{sec:retrieval-usecase}).
Reported details include hyperparameter settings, model configurations,
prompts, and hardware specifications. Due to strict data-privacy
constraints, the proprietary enterprise logs and trained model weights
cannot be released; however, the pipeline and its configurations are
documented within the paper, and the methodology can be applied to
private datasets conforming to the same schema.

\section*{Limitations}

\mbox{FineSum} is trained and evaluated on proprietary support logs from a specific technical hardware domain; its generalization to other domains has not been assessed. While the distillation methodology is domain-agnostic and could be applied to other technical communication channels with specialized terminology, each new domain would require retraining with domain-appropriate teacher-generated targets. Because supervised fine-tuning relies on summaries generated by a teacher model, any inaccuracies in the teacher output may propagate to the student model. The inability to release the dataset limits exact community replication of model weights and reported metrics. Additionally, while \mbox{FineSum} improves downstream retrieval performance, it is a summarization model and does not explicitly optimize embedding alignment for dense retrieval outside the retriever used in our experiments.

\bibliography{finesum}

\end{document}